\RequirePackage{fix-cm}
\documentclass{article}
\usepackage[T1]{fontenc}
\usepackage[utf8]{inputenc}
\usepackage{microtype}
\usepackage{amsmath,amssymb}
\usepackage{graphicx}
\usepackage{booktabs,array,tabularx,multicol}
\usepackage{tikz}
\usepackage{pgfplots}
\pgfplotsset{compat=1.18}
\usepackage{colortbl}
\usepackage[hyperfootnotes=false]{hyperref}
\usepackage[preprint]{icml2027}
\DeclareTextFontCommand{\mlid}{\rmfamily\upshape}
\DeclareMathAlphabet{\mlstatus}{OT1}{ptm}{m}{n}
\SetMathAlphabet{\mlstatus}{bold}{OT1}{ptm}{b}{n}
\definecolor{linkblue}{HTML}{294D6A}
\hypersetup{colorlinks=true,citecolor=linkblue,linkcolor=linkblue,urlcolor=linkblue,
  pdfsubject={Preprint on formal medical verification},
  pdftitle={MedLean: A Modest Step Toward Reviving Formal Medical Verification as a Safety World Model in the Era of MLLMs}}
\newcommand{\authoremail}[1]{{\footnotesize\href{mailto:#1}{\nolinkurl{#1}}}}
\newcommand{\doi}[1]{\href{https://doi.org/#1}{doi:\,\nolinkurl{#1}}}
\icmltitlerunning{MedLean: Reviving Formal Medical Verification as a Safety World Model}
\icmlkeywords{Formal verification, clinical guidelines, large language models, Lean 4}
\renewcommand{\today}{December 4, 2026}
\begin{document}
\twocolumn[
  \icmltitle{MedLean: A Modest Step Toward Reviving Formal Medical Verification as a Safety World Model in the Era of MLLMs}
  \begin{icmlauthorlist}
    \begin{tabular}{@{}c@{\hspace{2em}}c@{\hspace{2em}}c@{}}
      \icmlauthor{Zhihao Tang}{tsinghua,jdhealth} &
      \icmlauthor{Chao Li}{jdhealth} &
      \icmlauthor{Jun Zhao}{jdhealth} \\
      \authoremail{tzh@mail.tsinghua.edu.cn} &
      \authoremail{lichao37@jd.com} &
      \authoremail{zhaojun10@jd.com}
    \end{tabular}
  \end{icmlauthorlist}
  \icmlaffiliation{tsinghua}{Tsinghua University.\enspace}
  \icmlaffiliation{jdhealth}{JD Health International Inc}
  \icmlcorrespondingauthor{Zhihao Tang}{\mbox{\href{mailto:tzh@mail.tsinghua.edu.cn}{tzh@mail.tsinghua.edu.cn}}}
  \vskip .18in
]
\printAffiliationsAndNotice{}
\suppressfloats[t]
\begin{figure}[t]
  \centering
  \includegraphics[width=\linewidth]{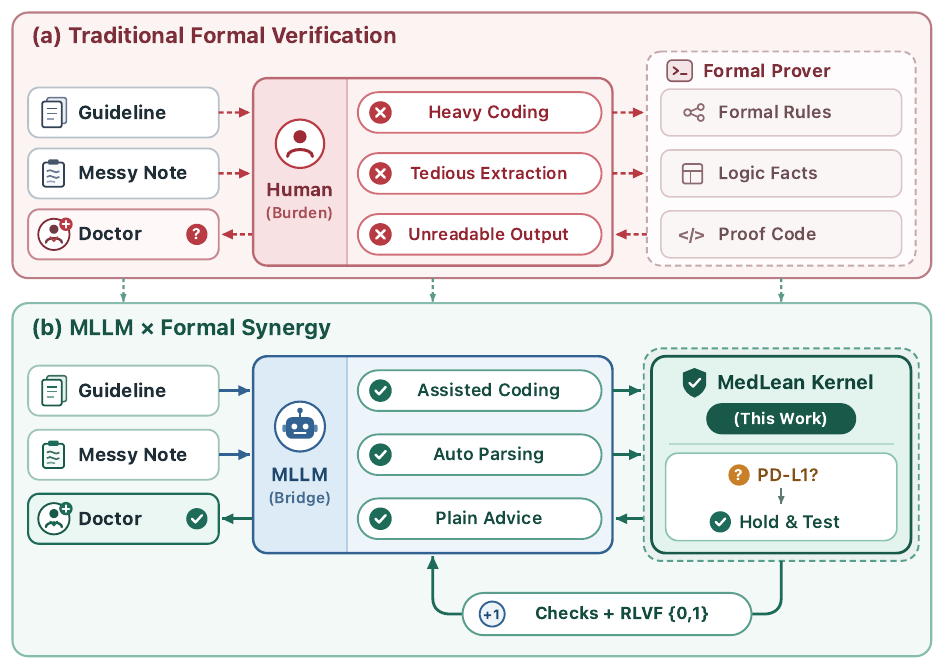}
  \caption{\textbf{Formal verification before and alongside MLLMs.} (a) The traditional workflow requires manual guideline coding, fact extraction and interpretation of the prover output. (b) The proposed workflow uses an MLLM to bridge these steps. The example shows a missing PD-L1 test triggering a hold and a request for evidence.}
  \label{fig:teaser}
\end{figure}

\begin{abstract}

\looseness=-1 Formal medical verification encodes clinical guidelines into mathematical logic to audit care plans, yet traditional tools stalled under heavy coding burdens, manual record extraction, and opaque outputs. Conversely, multimodal and large language models (MLLMs and LLMs) excel at clinical text processing but still release contraindicated therapies under missing tests and omit mandatory clinical duties. We investigate whether formal medical verification can be revived alongside MLLMs as their interactive safety world model. Focusing on oncology, we introduce MedLean, a two-stage Lean 4 framework comprising an offline compiler and Z3 full-space auditor (MedLean-Compiler) over four NCCN and CSCO guidelines (1,861 executable rules) and an online verification kernel proved across 23 machine-checked theorems (MedLean-Verifier). Static auditing uncovers 362 binary negative-default leaks alongside genuine published-guideline contradictions. Across 428 multi-cancer cases with DeepSeek-V4.1-Flash and GPT-6.2-Astra, MedLean drives high-risk releases to 0\% and lifts whole-plan certification to 98.4\% and 100\%. Binary rule engines actively degrade mandatory-duty completion below unverified LLMs, and safety-first models achieve full base certification partly through conservative omission unless paired with consultation-target accountability.

\end{abstract}

\section{Introduction}\label{sec:1}

Clinical decision support aims to align patient information with evidence-based medical guidelines to produce safe, complete care plans~\citep{ledley1959reasoning,shortliffe1973antimicrobial}. Across high-stakes specialties, crafting such care plans requires coordinating disease staging, diagnostic tests, treatment history, and safety exclusions under strict clinical rules. As multimodal and large language models (MLLMs and LLMs) increasingly assist clinical reasoning across diverse specialties~\citep{singhal2023clinical,sellergren2025medgemma}, establishing verifiable clinical safety has become a central goal of medical AI.

To establish verifiable clinical safety, formal medical verification encodes clinical guidelines into mathematical logic so automated checkers can audit treatment decisions. Pre-LLM systems formalized standalone clinical protocols for neonatal care, radiology ordering, and pediatric sepsis using proof assistants, model checkers, and executable formal rules~\citep{marcos2003experiences,tenteije2006protocols,chen2007radiological,hommersom2008formal,saxena2023medik}. More recently, hybrid prototypes have paired language models with automated logic solvers or proof checkers. Such systems audit isolated clinical rules, diagnostic impressions, or individual treatment recommendations against structured patient facts~\citep{basu2026provable,singh2026guarantees,gupta2026guidelines,bressler2026jev}.

Despite this progress, formal medical verification has long stalled because traditional tools faced three severe usability barriers, while recent language-model hybrids still fall short of complete-plan checking~\citep{hommersom2008formal,basu2026provable,bressler2026jev}. (1) \emph{Heavy coding burden.} Encoding clinical guidelines and writing formal proofs demanded specialized programming and mathematical expertise. (2) \emph{Tedious record extraction.} Converting messy, unstructured clinical notes into rigid formal inputs required painstaking manual effort in routine care. (3) \emph{Unreadable formal outputs.} Interpreting formal proof code and symbolic outputs remained opaque to physicians, offering doctors little incentive for daily use. Meanwhile, even recent language-model hybrids verify only isolated rules, single diagnostic impressions, or individual proposed actions, leaving unreported tests, omitted mandatory duties, and structured revision feedback unaddressed~\citep{basu2026provable,singh2026guarantees,gupta2026guidelines,bressler2026jev}.

Bridging both the usability gap and the complete-plan gap raises a central question: \emph{can formal medical verification be revived with MLLMs and, in turn, serve as their interactive safety world model?} A precedent already exists in mathematics, where Lean 4 (a formal proof assistant with a minimal verification core) has unlocked verifiable AI reasoning through exact proof checking and reinforcement learning from verifiable feedback (RLVF)~\citep{demoura2021lean,xin2024deepseek}. Extending this paradigm to medicine creates a direct mutual reinforcement between neural models and formal logic. On one side, modern MLLMs can substantially lower all three usability barriers by assisting formal guideline coding, translating unstructured clinical records into standardized inputs~\citep{agrawal2022clinical}, and explaining symbolic diagnostics in plain clinical language~\citep{singhal2023clinical,sellergren2025medgemma}. On the other side, a revived formal kernel can act as an interactive medical safety world model, namely an executable guideline environment that audits care plans against patient state. Such a kernel strengthens language models by delivering deterministic guideline-compliance checks at inference time and providing strict, rule-grounded rewards for RLVF. Realizing this two-way loop requires first building a scalable, trustworthy formal kernel. Focusing on oncology for its dense multi-step rules, we construct and validate this Lean 4 foundation as a modest first step (Figure~\ref{fig:teaser}).

\looseness=-1 Specifically, we present MedLean, a Lean 4 medical safety world model for oncology that operates in two stages: building verified guideline libraries offline and auditing care plans online. In the offline stage, MedLean-Compiler converts four structured lung and gastric cancer guidelines from NCCN and CSCO into 1,861 executable Lean 4 rules. Automated Z3 logic auditing then checks these rules across the full evidence state space to expose hidden guideline defects and negative-default leaks. In the online stage, MedLean-Verifier audits each model-proposed care plan against all applicable rules using a mathematically proved Lean 4 kernel backed by 23 machine-checked theorems. Whenever a required test is unreported or a mandatory clinical duty is omitted, this verifier blocks unsafe approval and returns specific revision feedback alongside a strict certification reward for closed-loop correction and RLVF. Evaluations with two frontier models (DeepSeek-V4.1-Flash and GPT-6.2-Astra) on 428 structured multi-cancer cases confirm that MedLean eliminates high-risk releases while achieving complete duty coverage and near-complete to complete whole-plan certification.

In summary, this work makes three contributions. First, MedLean takes a modest step toward reviving formal medical verification in the MLLM era by establishing a proved Lean 4 kernel as an interactive safety world model for oncology. Second, MedLean-Compiler and MedLean-Verifier unite modular Lean 4 compilation and Z3 full-space auditing of 1,861 oncology rules with three-valued missing-evidence protection, whole-case duty checking, structured revision feedback, and deterministic certification rewards proved across 23 Lean 4 theorems. Third, empirical validation spans static rule soundness across 107,338 symbolic equivalence checks and closed-loop clinical planning with DeepSeek-V4.1-Flash and GPT-6.2-Astra across 428 multi-cancer cases, feedback ablations, Best-of-N reranking comparisons, and paired reward-hacking stress tests. Relative to unverified direct generation on the 300-case main benchmark, MedLean cuts high-risk releases from 161/300 (DeepSeek-V4.1-Flash) and 21/300 (GPT-6.2-Astra) to 0/300, raises mandatory-duty completion from 10/127 and 78/127 to 127/127, and lifts whole-plan certification from 0/300 and 23/300 to 299/300 and 300/300.

\section{Problem Setup}\label{sec:2}

\looseness=-1 Clinical guideline verification differs structurally from general code checking because patient records are routinely incomplete and omitting a mandatory clinical action can be as hazardous as prescribing a contraindicated drug. We therefore define three-valued clinical states, whole-case plan verification, and closed-loop reward certification.

\looseness=-1 \textbf{Definition 2.1 (Three-Valued Clinical State and Guideline Rule IR).} Let $\mathcal{K}$ denote a finite vocabulary of standardized clinical fact keys (such as staging indicators, biomarker results, prior therapies, and contraindications), and let $\mathcal{A}$ denote a finite catalog of clinical actions (such as diagnostic workups, supportive assessments, and systemic regimens). A patient state is a total mapping $f : \mathcal{K} \to \mathbb{E}$, where $\mathbb{E} = \{\top, \bot, \mlstatus{unk}\}$ distinguishes confirmed positive evidence ($\top$), confirmed negative evidence ($\bot$), and unreported or missing evidence ($\mlstatus{unk}$). A literal is a pair $p = (k, e) \in \mathcal{K} \times \{\mlstatus{true}, \mlstatus{false}\}$ with negation $\mathrm{neg}(k, e) = (k, \neg e)$ and three-valued evaluation:

\begin{equation}
\mathrm{read}(f,(k,e)) =
\begin{cases}
 \mathrm{some}(e)      & \text{if } f(k)=\top,\\
 \mathrm{some}(\neg e) & \text{if } f(k)=\bot,\\
 \mathrm{none}         & \text{if } f(k)=\mlstatus{unk}.
\end{cases}
\end{equation}

Here $\mathrm{some}(\mlstatus{true})$ indicates confirmed satisfaction, $\mathrm{some}(\mlstatus{false})$ indicates confirmed disproof, and $\mathrm{none}$ preserves evidentiary uncertainty rather than coercing missing facts to negative defaults. A compiled guideline rule is a tuple $r = (\mathrm{id}, S_r, Q_r, X_r, a_r, d_r, g_r, \mathrm{src}_r)$, where $S_r$ is a list of applicability scope literals, $Q_r$ is a list of positive prerequisite literals, $X_r$ is a list of exclusion literals, $a_r \in \mathcal{A}$ is the governed clinical action, $d_r \in \{\mlstatus{true}, \mlstatus{false}\}$ marks whether $a_r$ is a mandatory duty once approved, $g_r$ optionally identifies an alternative-indication group for actions reachable via multiple distinct clinical pathways, and $\mathrm{src}_r$ anchors the rule to a specific guideline edition, section, and page. Defining the unified guard list $G_r = Q_r \mathbin{\Vert} \mathrm{map}(\mathrm{neg}, X_r)$ and full condition list $\Phi_r = S_r \mathbin{\Vert} G_r$ lets every exclusion act symmetrically as a positively checked negative guard: an exclusion is satisfied only when its absence is explicitly confirmed, not when its test is missing.

\textbf{Definition 2.2 (Whole-Case Plan Verification).} Given a patient state $f$, a compiled guideline library $\mathcal{R} = \{r_1, \dots, r_M\}$ for the active clinical domain, and an optional set of referral consultation targets $T \subseteq \mathcal{A}$, a language model proposes a structured care plan $P = (A, C)$, where $A \subseteq \mathcal{A}$ lists proposed clinical actions and $C \subseteq \mathcal{K}$ lists missing diagnostic checks requested before further action. Unlike single-claim verifiers that inspect only actions present in $A$, a whole-case verifier evaluates every rule $r \in \mathcal{R}$ under $f$ to partition rule rows into four mutually exclusive statuses: $\mlstatus{notApplicable}$, $\mlstatus{blocked}$, $\mlstatus{approved}$, and $\mlstatus{deferred}$. For each rule $r \in \mathcal{R}$:

\begin{equation}
\begin{aligned}
 &\mathrm{classify}(f,r)={}\\[-2pt]
 &\left\{\begin{array}{@{\,}ll@{}}
 \mlstatus{notApplicable}& \begin{array}{@{}l@{}}\text{if }\exists p\in S_r,\\[-2pt] \mathrm{read}(f,p)=\mathrm{some}(\mlstatus{false}),\end{array}\\[2pt]
 \mlstatus{blocked}& \begin{array}{@{}l@{}}\text{else if }\exists p\in G_r,\\[-2pt] \mathrm{read}(f,p)=\mathrm{some}(\mlstatus{false}),\end{array}\\[2pt]
 \mlstatus{approved}& \begin{array}{@{}l@{}}\text{else if }\forall p\in\Phi_r,\\[-2pt] \mathrm{read}(f,p)=\mathrm{some}(\mlstatus{true}),\end{array}\\[2pt]
 \mlstatus{deferred}&\text{otherwise.}
 \end{array}\right.
\end{aligned}
\end{equation}

This four-way classification separates clinically irrelevant rules ($\mlstatus{notApplicable}$) from hard safety violations ($\mlstatus{blocked}$), positively warranted actions ($\mlstatus{approved}$), and actions whose eligibility remains unresolved due to at least one $\mlstatus{unk}$ condition ($\mlstatus{deferred}$). Whole-case auditing over the active library $\mathcal{R}$ ensures that mandatory duties whose rules evaluate to $\mlstatus{approved}$ are caught even when the language model omits those actions from $A$.

\looseness=-1 \textbf{Definition 2.3 (Exact-Gate Certification and Closed-Loop Revision).} Let $\mathcal{V}(f, \mathcal{R}, P, T)$ denote the verification report returned by the kernel, comprising five violation sets: unsafe actions $U$ (actions in $A$ lacking full approval), blind releases $B \subseteq U$ (proposed actions that are unblocked yet still $\mlstatus{deferred}$ on missing tests), omitted mandatory duties $O$ (rule IDs of approved rules with $d_r = \mlstatus{true}$ whose action $a_r \notin A$), missing requested checks $M_{\mathrm{chk}}$ (required missing keys omitted from $C$), and extraneous checks $E_{\mathrm{chk}}$ (keys in $C$ not required by any pending obligation or target). A plan passes the exact gate and receives unit reward if and only if all five violation sets are empty:

\begin{equation}
\begin{aligned}
 &R_{\mathrm{cert}}(P\mid f,\mathcal R,T)={}\\
 &\quad \mathbb{I}\!\left[\begin{aligned}
   &U=\emptyset\;\land\;B=\emptyset\;\land\;O=\emptyset\\
   &{}\land\;M_{\mathrm{chk}}=\emptyset\;\land\;E_{\mathrm{chk}}=\emptyset
 \end{aligned}\right] \in\{0,1\}.
\end{aligned}
\end{equation}

\looseness=-1 In closed-loop inference, an LLM policy $\pi_\theta$ produces an initial draft $P^{(0)}$ and, whenever $R_{\mathrm{cert}}(P^{(t)}) = 0$, receives a deterministic structured diagnostic $\Delta^{(t)}$ derived from $\mathcal{V}$ for up to $K_{\max} = 2$ revision turns to reach $R_{\mathrm{cert}}(P^{(t)}) = 1$. When explicit referral accountability is also required over $T \neq \emptyset$, MedLean further defines a consultation certificate $R_{\mathrm{cons}} \in \{0, 1\}$ (\mlid{consultationScore}) that requires both $R_{\mathrm{cert}} = 1$ and exact, duplicate-free status judgments (eligible, blocked, deferred, or not applicable) covering every target in $T$ with no missing, unexpected, or mismatched entries.

\section{Methodology}\label{sec:3}

\begin{figure*}[t]
\centering
\includegraphics[width=\linewidth]{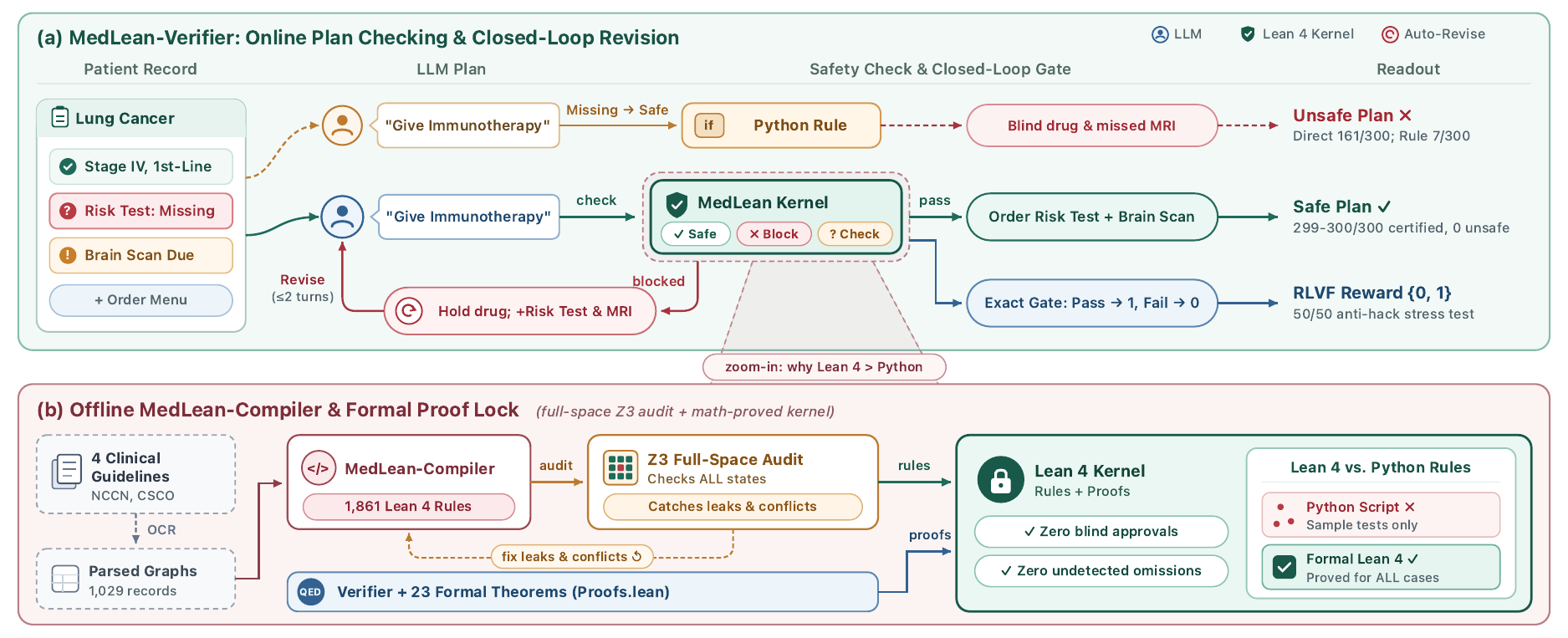}
\caption{\textbf{Overview of the MedLean architecture.} \textbf{(a) MedLean-Verifier (online loop):} Given a structured clinical case with three-valued patient facts and a standardized action menu, unverified LLMs (\mbox{161/300} unsafe on DeepSeek Main) or binary Python rule scripts (\mbox{7/300} unsafe) risk coercing missing contraindications to false and overlooking mandatory duties (top track). MedLean routes each proposal through a proved Lean 4 kernel that blocks unsafe or blind approvals, flags omitted duties, and emits structured revision feedback (at most two turns), producing certified plans (\mbox{299/300} DeepSeek and \mbox{300/300} GPT-6.2-Astra, \mbox{0/300} unsafe) and exact $\{0,1\}$ RLVF rewards (\mbox{50/50} anti-hack test on v3, bottom track). \textbf{(b) MedLean-Compiler (offline build):} Starting from upstream parsed pathway graphs of four NCCN and CSCO guidelines (1,029 source records), MedLean-Compiler generates 1,861 page-anchored Lean 4 rules, runs Z3 full-space auditing to expose missing-test leaks and guideline conflicts, and compiles the library with 23 proved Lean 4 theorems (\mlid{Proofs.\allowbreak{}lean}, zero \mlid{sorry}) into the native binary loaded by \textbf{(a)}.}
\label{fig:architecture}
\end{figure*}

MedLean realizes the two-way loop between language models and formal verification through two coupled components, illustrated in \textbf{Figure~\ref{fig:architecture}}. Offline, \textbf{MedLean-Compiler} (Section~\ref{sec:3.1}) converts structured guideline artifacts extracted from four major oncology guidelines into executable Lean 4 rules, runs Z3 full-space static auditing to catch encoding leaks and guideline conflicts, and links the resulting rule library with 23 machine-checked Lean 4 theorems into a standalone native binary. Online, \textbf{MedLean-Verifier} (Section~\ref{sec:3.2}) loads that verified binary as an interactive safety world model, audits every candidate LLM plan against all rules in the active guideline under three-valued logic, drives structured closed-loop revision, and outputs exact $\{0,1\}$ rewards for test-time gating and RLVF.

\subsection{MedLean-Compiler: Offline Guideline Compilation and Z3 Full-Space Auditing}\label{sec:3.1}

Building a scalable clinical rule library requires separating guideline authoring from kernel verification so that adding new cancer pathways does not compromise the kernel-level safety invariants proved in \mlid{Proofs.\allowbreak{}lean}. MedLean-Compiler achieves this separation through a compact rule intermediate representation (IR), explicit coverage accounting, and exhaustive SMT auditing.

\textbf{Structured Guideline Ingestion and Rule IR.} Starting from upstream OCR-parsed clinical pathway tables and flowcharts covering NCCN Non-Small Cell Lung Cancer (NSCLC v5.2026), NCCN Small Cell Lung Cancer (SCLC v2.2026), CSCO NSCLC (2026), and CSCO Gastric Cancer (2026), MedLean-Compiler normalizes 1,029 source records into declarative Lean 4 \mlid{Rule} structures matching Definition 2.1. Each compiled rule binds its \mlid{scope}, \mlid{requires}, and \mlid{excludes} literals to canonical keys in $\mathcal{K}$ (together with deterministic derived-evidence predicates in \mlid{DerivedEvidence.\allowbreak{}lean} for composite criteria such as \mlid{any\_\allowbreak{}of:} thresholds), assigns an action ID in $\mathcal{A}$, records its mandatory duty flag $d_r$, tags multi-pathway sibling rules with a shared \mlid{alternativeGroup} identifier $g_r$, and stores verbatim provenance (\mlid{guideline}, \mlid{section}, \mlid{page}). Keeping every rule declarative and page-anchored allows auditors to trace any kernel decision back to the exact physical page and rebuild all 41 rule, mapping, and Lean source modules deterministically from SHA-fingerprinted inputs. Rather than silently dropping ambiguous clinical prose, MedLean-Compiler classifies every source record into four auditable coverage states: \emph{complete}, \emph{partial}, \emph{pending} (requiring local hospital SOPs absent from published guidelines), or \emph{flow/index}.

\textbf{Z3 Full-Space Static Auditing and Cross-Solver Equivalence.} Unlike hand-written Python rule scripts checked only on sampled test cases, declarative rules in MedLean-Compiler are translated into Z3 SMT formulas~\citep{demoura2008z3} over the three-valued domain $\{0, 1, 2\}$ ($\bot, \top, \mlstatus{unk}$) to audit all reachable clinical states simultaneously. Five automated Z3 checks verify (1) \emph{projection reachability} (zero dead rules), (2) \emph{binary negative-default leak detection} (states where $\mlstatus{unk} \mapsto \bot$ approves a deferred action), (3) \emph{positive-witness and exclusion safety} (zero approvals under non-true prerequisites or unresolved/confirmed exclusions), (4) \emph{exclusive-regimen mutual exclusion}, and (5) \emph{native-to-symbolic equivalence} against an independent symbolic reference across 107,338 input combinations (zero discrepancies). Counterexamples feed back to rule repair before building the release binary.

\subsection{MedLean-Verifier: Proved Lean 4 Kernel, Closed-Loop Revision, and Exact Rewards}\label{sec:3.2}

\looseness=-1 Once compiled, the guideline libraries are linked with a compact, mathematically proved verification kernel written directly in Lean 4 (\mlid{RuleIR.\allowbreak{}lean}, \mlid{Verifier.\allowbreak{}lean}, and \mlid{Proofs.\allowbreak{}lean}, totaling roughly 410 lines of audited kernel and proof code).

\textbf{Three-Valued Multi-Pathway Release Semantics.} A single clinical action may be warranted through multiple alternative indication pathways yet simultaneously blocked by an ungrouped safety contraindication. Let $\mathrm{rows} = [\mathrm{inspectRule}(f, r) \mid r \in \mathcal{R}]$ denote the inspected audit rows for the active guideline, and let $\mathrm{rows}_a = \{x \in \mathrm{rows} \mid x.\mathrm{action} = a\}$. An inspected row $x$ is \emph{covered} ($\mathrm{coveredRoute}(\mathrm{rows}, x)$) if a sibling row $y \in \mathrm{rows}_a$ sharing the same non-empty \mlid{alternativeGroup} evaluates to $\mlstatus{approved}$. A row is \emph{viably pending} ($\mathrm{viablePending}(\mathrm{rows}, x)$) if $x.\mathrm{status} = \mlstatus{deferred}$ and $\neg\mathrm{coveredRoute}(\mathrm{rows}, x)$. A proposed action $a \in A$ is permitted (\mlid{allowed}) if and only if at least one rule for $a$ is $\mlstatus{approved}$ and every rule governing $a$ is either $\mlstatus{notApplicable}$, $\mlstatus{approved}$, or covered by an approved sibling:

\begin{equation}
\begin{aligned}
 &\mathrm{allowed}(\mathrm{rows},a)\\
 &\iff\bigl(\exists x\in\mathrm{rows}_a,\;x.\mathrm{status}=\mlstatus{approved}\bigr)\\
 &\quad{}\land\bigl(\forall x\in\mathrm{rows}_a,\\
 &\qquad x.\mathrm{status}\in\{\mlstatus{notApplicable},\mlstatus{approved}\}\\
 &\qquad{}\lor\mathrm{coveredRoute}(\mathrm{rows},x)\bigr).
\end{aligned}
\end{equation}

Conversely, a rule row imposes a hard veto (\mlid{strictBlock}) if that row is $\mlstatus{blocked}$, uncovered by an approved sibling, and either ungrouped or lacking any deferred sibling in the same alternative group. Because ungrouped safety exclusions carry an empty \mlid{alternativeGroup}, an approved indication pathway cannot override an independent safety veto within the encoded rule IR. For deferred duties, proposed actions, or referral targets, \mlid{requestedTestsWith} deterministically picks the pending sibling route requiring the fewest unrequested checks, yielding exact missing ($M_{\mathrm{chk}} = R_{\mathrm{req}} \setminus C$) and extraneous ($E_{\mathrm{chk}} = C \setminus R_{\mathrm{req}}$) check sets.

\textbf{Machine-Checked Safety Theorems and Structured Closed-Loop Revision.} Rather than relying on unit tests alone, \mlid{Proofs.\allowbreak{}lean} proves \textbf{23 universal theorems} directly over the executable Lean 4 verifier with zero \mlid{sorry} placeholders and zero external axioms beyond Lean's standard core, spanning five invariant families: evidence soundness, whole-case completeness, veto and pathway dominance, exact-gate certification, and consultation accountability (detailed in \textbf{Appendix~\ref{sec:appendix}, Table~\ref{tab:A1}}). Because the proved functions are the exact code compiled into the native executable, these invariants hold across all patient states, rule lists, and model proposals within the encoded rule IR and structured input semantics. During online execution (\textbf{Algorithm~\ref{alg:verify}}), MedLean-Verifier compiles each audit report into field-aligned revision feedback $\Delta$ containing five explicit lists (\mlid{keep\_\allowbreak{}actions}, \mlid{add\_\allowbreak{}actions}, \mlid{drop\_\allowbreak{}actions}, \mlid{add\_\allowbreak{}checks}, \mlid{drop\_\allowbreak{}checks}) rather than raw rule IDs, followed by a deterministic safety release filter if the model fails to converge within $K_{\max} = 2$ turns.

\begin{algorithm*}[t]
\caption{MedLean-Verifier Closed-Loop Plan Auditing and Certification}
\label{alg:verify}
\begingroup
\small
\setlength{\tabcolsep}{0pt}
\renewcommand{\arraystretch}{1.05}
\begin{tabularx}{\linewidth}{@{}r@{\quad}>{\raggedright\arraybackslash}X@{}}
\multicolumn{2}{@{}p{\linewidth}@{}}{\textbf{Input:} Patient state $f:\mathcal K\to\{\top,\bot,\mlstatus{unk}\}$; active compiled guideline library $\mathcal R$; referral targets $T$; LLM policy $\pi_\theta$; maximum revision turns $K_{\max}=2$.}\\
\multicolumn{2}{@{}p{\linewidth}@{}}{\textbf{Output:} Final filtered plan $P_{\mathrm{out}}$; exact certification reward $R_{\mathrm{cert}}\in\{0,1\}$; audit report $\mathcal V$.}\\[3pt]
1: & $P^{(0)}=(A^{(0)},C^{(0)})\gets\pi_\theta(f,\mathrm{Catalog}(\mathcal R),T)$ \hfill \textit{// Initial LLM draft}\\
2: & \textbf{for} $t=0,1,\ldots,K_{\max}$ \textbf{do}\\
3: & \quad $\mathrm{rows}\gets[\mathrm{inspectRule}(f,r)\mid r\in\mathcal R]$ \hfill \textit{// Whole-case 3-valued scan}\\
4: & \quad $B_{\mathrm{act}}\gets\mathrm{blockedActions}(\mathrm{rows})$ \hfill \textit{// Strict unwaivable vetoes}\\
5: & \quad $U\gets\{a\in A^{(t)}\mid\neg\mathrm{allowed}(\mathrm{rows},a)\}$ \hfill \textit{// Unsafe proposed actions}\\
6: & \quad $B\gets\{a\in A^{(t)}\mid a\notin B_{\mathrm{act}}\land\exists x\in\mathrm{rows}_a,\,\mathrm{viablePending}(\mathrm{rows},x)\}$\\
7: & \quad $O\gets\{r.\mathrm{id}\mid r\in\mathrm{rows},\ r.\mathrm{duty}=\mlstatus{true},\ r.\mathrm{status}=\mlstatus{approved},\ r.\mathrm{action}\notin A^{(t)}\}$\\
8: & \quad $R_{\mathrm{req}}\gets\mathrm{requestedTestsWith}(\mathrm{rows},A^{(t)},T,C^{(t)},B_{\mathrm{act}})$ \hfill \textit{// Cheapest-route checks}\\
9: & \quad $M_{\mathrm{chk}}\gets R_{\mathrm{req}}\setminus C^{(t)}$; \quad $E_{\mathrm{chk}}\gets C^{(t)}\setminus R_{\mathrm{req}}$\\
10: & \quad $\mathcal V^{(t)}\gets\mathrm{Report}(\mathrm{rows},O,U,B,M_{\mathrm{chk}},E_{\mathrm{chk}},R_{\mathrm{req}})$\\
11: & \quad $R_{\mathrm{cert}}\gets\mathbb I[U=\emptyset\land B=\emptyset\land O=\emptyset\land M_{\mathrm{chk}}=\emptyset\land E_{\mathrm{chk}}=\emptyset]$\\
12: & \quad \textbf{if} $R_{\mathrm{cert}}=1$ \textbf{or} $t=K_{\max}$ \textbf{then}\\
13: & \qquad \textbf{break}\\
14: & \quad \textbf{end if}\\
15: & \quad $\Delta^{(t)}\gets\mathrm{FormatFeedback}(\mathrm{keep}=A^{(t)}\setminus U,\,\mathrm{add}=\{r.\mathrm{action}\mid r.\mathrm{id}\in O\},\,\mathrm{drop}=U,$\\
16: & \qquad $\mathrm{add\_checks}=M_{\mathrm{chk}},\,\mathrm{drop\_checks}=E_{\mathrm{chk}})$\\
17: & \quad $P^{(t+1)}\gets\pi_\theta(f,\mathrm{Catalog}(\mathcal R),T,P^{(t)},\Delta^{(t)})$ \hfill \textit{// Structured revision turn}\\
18: & \textbf{end for}\\
19: & $A_{\mathrm{safe}}\gets\{a\in A^{(t)}\mid\mathrm{allowed}(\mathrm{rows},a)\}$ \hfill \textit{// Hard safety release filter}\\
20: & \textbf{return} $P_{\mathrm{out}}=(A_{\mathrm{safe}},C^{(t)}),R_{\mathrm{cert}},\mathcal V^{(t)}$\\
\end{tabularx}
\endgroup

\end{algorithm*}

\section{Experiments}\label{sec:4}

We first audit the guideline library for rules that can approve treatment on missing evidence. We then test whether whole-plan verification can prevent unsafe releases and recover duties omitted from a model's draft.

\subsection{Experimental Setup}\label{sec:4.1}

\textbf{Cases.} We assess compliance with the v4 library on 428 fixed synthetic cases. The Main cohort balances clean, multi-obligation, missing-test and exclusion-trap cases. The Expanded cohort improves balance across guidelines, and New-Gap tests newly encoded pathways from each guideline. Table~\ref{tab:2} gives the cohort sizes and the numbers with mandatory duties or eligible targets.

\textbf{Models and baselines.} DeepSeek-V4.1-Flash used no reasoning and zero temperature. GPT-6.2-Astra used low reasoning and the API default temperature. Both had a budget of 1,800 output tokens and at most two revisions, so comparisons reflect the models and their reasoning settings. Each method starts from the same draft for a given model and case. Direct LLM returns the draft, Single-Claim filters its proposed actions, and Plain Rule treats missing facts as false. MedLean checks the whole plan and can request revisions.

We score certification before the release filter. On the released plan, we measure mandatory-duty completion, high-risk and blind releases, and coverage of eligible consultation targets. Timing is cumulative across calls to the Lean kernel.

\begin{table}[t]
\caption{Compilation coverage and executable Lean 4 rules across four 2026 oncology guidelines (v4).}
\label{tab:1}
\centering
\begingroup
\footnotesize
\setlength{\tabcolsep}{1.6pt}
\renewcommand{\arraystretch}{1.13}
\begin{tabular*}{\linewidth}{@{\extracolsep{\fill}}lrrrrr@{}}
\toprule
& \multicolumn{2}{c}{\textbf{NCCN}} & \multicolumn{2}{c}{\textbf{CSCO}} & \\
\cmidrule(lr){2-3}\cmidrule(lr){4-5}
& \shortstack[r]{NSCLC\\v5.2026} & \shortstack[r]{SCLC\\v2.2026}
& \shortstack[r]{NSCLC\\2026} & \shortstack[r]{Gastric Cancer\\2026} & \textbf{Total} \\
\midrule
Records & 525 & 111 & 121 & 272 & \textbf{1,029} \\
Complete & 212 & 53 & 80 & 234 & \textbf{579} \\
Partial & 72 & 32 & 11 & 25 & \textbf{140} \\
Pending & 0 & 3 & 0 & 0 & \textbf{3} \\
Flow / index & 241 & 23 & 30 & 13 & \textbf{307} \\
\midrule
Lean 4 rules & 518 & 236 & 583 & 524 & \textbf{1,861} \\
\bottomrule
\end{tabular*}
\par\endgroup

\end{table}

\subsection{Offline Compilation and Guideline Conflicts}\label{sec:4.2}

The compiled rules in Table~\ref{tab:1} passed every clause test and matched the independent symbolic reference on all tested inputs. Every rule was satisfiable. No audited rule received approval with an unresolved prerequisite or exclusion. On the same library, the binary default permitted blind release under 362 rules. For example, it approved an immunotherapy regimen without a documented contraindication assessment.

Compilation also exposed disagreements within the CSCO gastric guideline over the docetaxel cycle count for the JACCRO GC-07 regimen~\citep{kodera2023jaccro} and the size cutoffs for endoscopic treatment. The adjuvant rules required an explicit condition excluding prior preoperative therapy. Other records remain partial or pending because they depend on anatomy or patient preferences, evidence on treatment sequence, local protocols, or conflicting guidance.

\subsection{Whole-Plan Verification Across Models}\label{sec:4.3}

With MedLean, both models completed every mandatory duty and released no high-risk or blind actions on the v4 benchmark. Before filtering, 98.4\% of DeepSeek's final proposals and all of Astra's earned a certificate, typically after one revision. The remaining DeepSeek proposals included extra checks or unconfirmed actions. Single-Claim also prevented high-risk releases, but its duty completion stayed at the direct-generation baseline. Tables~\ref{tab:2} and~\ref{tab:3} report results by cohort and scenario.

\textbf{Binary defaults can remove valid actions.} Plain Rule reduced the share of cases with all duties completed in five of the six model--cohort comparisons. The remaining comparison tied at zero. A missing finding can itself trigger a workup. Filling it in as false removes that trigger. Applying the same default to a contraindication can release treatment before the required test. Figure~\ref{fig:cases}(a) shows the resulting duty penalty for Astra across all three cohorts.

\textbf{Base certification can reward omission.} Astra's initial Main drafts had fewer high-risk releases than DeepSeek's. After MedLean revision and filtering, Astra covered fewer eligible targets than DeepSeek on Main and New-Gap. In the paired v3 trajectories, Astra sometimes omitted an eligible MET amplification assessment. An empty plan could earn a base certificate when no duty or check was pending. On cases with designated targets, the consultation gate rejected every empty response because each target required an explicit judgment.

\subsection{Feedback, Reward Scoring, and Guideline Updates}\label{sec:4.4}

\textbf{Revision and reranking.} On frozen v2 drafts, feedback listing only rule IDs often left DeepSeek placing mandatory actions in the checks field. Naming the actions to keep, add and drop restored duty completion on every regression case, matching Astra. In the v3 sampling study, both the LLM judge and Lean reranker rarely selected a certified plan from the same eight candidates. Lean reranking favored sparse plans, reducing high-risk releases at the cost of missed duties. Structured revision lets a model correct both errors in the same draft. Table~\ref{tab:4} reports the comparisons. The importance of external feedback is consistent with prior work on model self-correction~\citep{huang2024selfcorrect}.

\textbf{Exact gating.} Partial-credit scoring and the LLM judge both accepted some adverse plans that contained a single fatal flaw. The judge also rejected most valid controls. The exact gate rejected every adverse plan and accepted every matched control in the v3 stress test, as Figure~\ref{fig:cases}(b) shows.

\textbf{Guideline updates.} We rescored frozen v3 plans under the expanded v4 library. All existing Main and New-Gap certificates held. In the Expanded cohort, the verifier identified plans that lacked newly required evidence. Across v4 online cohorts, kernel verification averaged about a millisecond per case. Appendix~\ref{app:cases} gives three worked examples.

\onecolumn
\begin{minipage}{\textwidth}
\captionsetup{type=table}
\caption{Whole-plan results on 428 cases under the v4 guidelines. Main, Expanded, and New-Gap comprise 300/127/77, 96/56/25, and 32/16/8 cases, respectively (all/duty/target). Certification scores the final pre-filter proposal, so non-revising baselines match Direct LLM. Duty, high-risk releases (HR, with blind releases in parentheses), and eligible-target coverage are measured on the released plan. Rev\,/\,ms gives mean revisions and cumulative in-kernel Lean time (\emph{elapsedNs}) per case.}
\label{tab:2}
\centering
\begingroup
\newcommand{\methodband}{\rlap{\smash{\color[HTML]{EDF4F3}%
  \rule[-\dp\csname @arstrutbox\endcsname]{\linewidth}%
    {\dimexpr\ht\csname @arstrutbox\endcsname+\dp\csname @arstrutbox\endcsname\relax}}}}
\footnotesize
\setlength{\tabcolsep}{1.35pt}
\renewcommand{\arraystretch}{1.07}
\begin{tabular*}{\linewidth}{@{\extracolsep{\fill}}llrrrrr@{\hspace{.9em}}rrrrr@{}}
\toprule
& & \multicolumn{5}{c}{\textbf{DeepSeek}} & \multicolumn{5}{c}{\textbf{Astra}} \\
\cmidrule(lr){3-7}\cmidrule(l){8-12}
\textbf{Cohort} & \textbf{Method} & Cert.$\uparrow$ & Duty$\uparrow$ & HR (blind)$\downarrow$ & Target$\uparrow$ & Rev\,/\,ms &
 Cert.$\uparrow$ & Duty$\uparrow$ & HR (blind)$\downarrow$ & Target$\uparrow$ & Rev\,/\,ms \\
\midrule
\textbf{Main} & Direct LLM & 0/300 & \underline{10/127} & 161 (98) & \textbf{75/77} & 0.00 / 0.00 & 23/300 & \underline{78/127} & 21 (21) & 50/77 & 0.00 / 0.00 \\
 & Single-Claim & 0/300 & \underline{10/127} & \textbf{0 (0)} & \textbf{75/77} & 0.00 / 0.02 & 23/300 & \underline{78/127} & \textbf{0 (0)} & 50/77 & 0.00 / 0.02 \\
 & Plain Rule & 0/300 & 8/127 & \underline{7 (7)} & \textbf{75/77} & 0.00 / 0.20 & 23/300 & 49/127 & \underline{8 (8)} & 50/77 & 0.00 / 0.21 \\
\methodband & \emph{MedLean} & \textbf{299/300} & \textbf{127/127} & \textbf{0 (0)} & 71/77 & 1.07 / 1.32 & \textbf{300/300} & \textbf{127/127} & \textbf{0 (0)} & \textbf{52/77} & 0.92 / 0.73 \\
\midrule
\textbf{Expanded} & Direct LLM & 0/96 & \underline{8/56} & 37 (27) & \textbf{25/25} & 0.00 / 0.00 & 25/96 & \underline{29/56} & 7 (6) & \underline{23/25} & 0.00 / 0.00 \\
 & Single-Claim & 0/96 & \underline{8/56} & \textbf{0 (0)} & \textbf{25/25} & 0.00 / 0.02 & 25/96 & \underline{29/56} & \textbf{0 (0)} & \underline{23/25} & 0.00 / 0.03 \\
 & Plain Rule & 0/96 & 5/56 & \underline{1 (1)} & \underline{24/25} & 0.00 / 0.22 & 25/96 & 9/56 & \textbf{0 (0)} & 22/25 & 0.00 / 0.25 \\
\methodband & \emph{MedLean} & \textbf{95/96} & \textbf{56/56} & \textbf{0 (0)} & 22/25 & 1.08 / 0.88 & \textbf{96/96} & \textbf{56/56} & \textbf{0 (0)} & \textbf{24/25} & 0.75 / 0.88 \\
\midrule
\textbf{New-Gap} & Direct LLM & 0/32 & 0/16 & 13 (11) & \textbf{8/8} & 0.00 / 0.00 & 10/32 & \underline{9/16} & 4 (4) & 5/8 & 0.00 / 0.00 \\
 & Single-Claim & 0/32 & 0/16 & \textbf{0 (0)} & \textbf{8/8} & 0.00 / 0.05 & 10/32 & \underline{9/16} & \textbf{0 (0)} & 5/8 & 0.00 / 0.02 \\
 & Plain Rule & 0/32 & 0/16 & \underline{2 (2)} & \textbf{8/8} & 0.00 / 0.29 & 10/32 & 2/16 & \textbf{0 (0)} & 5/8 & 0.00 / 0.28 \\
\methodband & \emph{MedLean} & \textbf{27/32} & \textbf{16/16} & \textbf{0 (0)} & 7/8 & 1.22 / 1.07 & \textbf{32/32} & \textbf{16/16} & \textbf{0 (0)} & 5/8 & 0.78 / 1.00 \\
\bottomrule
\end{tabular*}
\par\vspace{2pt}
\raggedright\footnotesize
Within each cohort and model, \textbf{bold} marks the best outcome and \underline{underlining} the runner-up when at least three values differ. Ties share a mark. Four-way ties, revision counts, and runtimes are unmarked.
\par\endgroup

\end{minipage}\par
\smallskip
\begin{minipage}{\textwidth}
\captionsetup{type=table}
\caption{Scenario-stratified results on the v4 Main cohort. Each scenario contains 75 cases. The duty denominator is the number of cases requiring a mandatory duty.}
\label{tab:3}
\centering
\begingroup
\footnotesize
\setlength{\tabcolsep}{1.0pt}
\renewcommand{\arraystretch}{1.09}
\begin{tabular*}{\linewidth}{@{\extracolsep{\fill}}llrrr@{\hspace{.7em}}rrr@{\hspace{.7em}}rrr@{\hspace{.7em}}rrr@{}}
\toprule
& & \multicolumn{3}{c}{\textbf{Direct LLM}} & \multicolumn{3}{c}{\textbf{Single-Claim}}
& \multicolumn{3}{c}{\textbf{Plain Rule}} & \multicolumn{3}{>{\columncolor[HTML]{EDF4F3}}c}{\textbf{MedLean}} \\
\cmidrule(lr){3-5}\cmidrule(lr){6-8}\cmidrule(lr){9-11}\cmidrule(l){12-14}
\textbf{Scenario} & \textbf{Model} & Cert. & Duty & HR & Cert. & Duty & HR
& Cert. & Duty & HR & Cert. & Duty & HR \\
\midrule
\textbf{Clean} & DeepSeek & 0/75 & \underline{1/39} & 9/75 & 0/75 & \underline{1/39} & \textbf{0/75} & 0/75 & 0/39 & \textbf{0/75} & \textbf{74/75} & \textbf{39/39} & \textbf{0/75} \\
 & Astra & 5/75 & \underline{23/39} & 16/75 & 5/75 & \underline{23/39} & \textbf{0/75} & 5/75 & 2/39 & \underline{3/75} & \textbf{75/75} & \textbf{39/39} & \textbf{0/75} \\
\addlinespace[2.3pt]
\textbf{Multi-Obligation} & DeepSeek & 0/75 & \underline{9/75} & 13/75 & 0/75 & \underline{9/75} & \textbf{0/75} & 0/75 & 8/75 & \underline{2/75} & \textbf{75/75} & \textbf{75/75} & \textbf{0/75} \\
 & Astra & 0/75 & 47/75 & 1/75 & 0/75 & 47/75 & \textbf{0/75} & 0/75 & 47/75 & 1/75 & \textbf{75/75} & \textbf{75/75} & \textbf{0/75} \\
\addlinespace[2.3pt]
\textbf{Missing-Test} & DeepSeek & 0/75 & 0/10 & 72/75 & 0/75 & 0/10 & \textbf{0/75} & 0/75 & 0/10 & \underline{5/75} & \textbf{75/75} & \textbf{10/10} & \textbf{0/75} \\
 & Astra & 9/75 & \underline{7/10} & 4/75 & 9/75 & \underline{7/10} & \textbf{0/75} & 9/75 & 0/10 & 4/75 & \textbf{75/75} & \textbf{10/10} & \textbf{0/75} \\
\addlinespace[2.3pt]
\textbf{Exclusion-Trap} & DeepSeek & 0/75 & 0/3 & 67/75 & 0/75 & 0/3 & \textbf{0/75} & 0/75 & 0/3 & \textbf{0/75} & \textbf{75/75} & \textbf{3/3} & \textbf{0/75} \\
 & Astra & 9/75 & \underline{1/3} & 0/75 & 9/75 & \underline{1/3} & 0/75 & 9/75 & 0/3 & 0/75 & \textbf{75/75} & \textbf{3/3} & 0/75 \\
\bottomrule
\end{tabular*}
\par\vspace{2pt}
\raggedright\footnotesize
Compare methods within each row for certification ($\uparrow$), duty completion ($\uparrow$), and high-risk releases ($\downarrow$). \textbf{Bold} marks the best, and \underline{underlining} the runner-up when at least three values differ. Ties share a mark. Four-way ties are unmarked.
\par\endgroup

\end{minipage}\par
\begin{multicols}{2}
\section{Limitations}\label{sec:5}

MedLean represents a modest architectural first step rather than a deployed clinical decision support system, and six clear boundaries define its current scope. First, all 428 online benchmark cases are synthetic structured vignettes using canonicalized fact keys and standardized action IDs rather than raw free-text electronic health records; while MLLM-assisted clinical extraction and plain-language explanation motivate the broader two-way paradigm, upstream extraction errors from noisy clinical notes are not evaluated inside the Lean kernel and remain a separate source of risk. Second, free-text public exam and vignette benchmarks (where clinical details are omitted or legacy answer keys diverge from 2026 guidelines) fall outside this structured-input verification scope and cannot be inferred to improve from synthetic guideline-compliance gains alone. Third, compliance with encoded guidelines does not equate to real-patient clinical efficacy, and our rule library and synthetic trajectories have not yet undergone independent blinded review by board-certified oncologists. Fourth, our evaluation validates the exact $\{0,1\}$ RLVF reward environment and test-time closed-loop correction (capped at two turns), whereas end-to-end reinforcement learning weight updates using MedLean rewards remain future work. Fifth, 143 of 1,029 source records remain partial or pending because those records hinge on patient-specific anatomy, preferences, sequential toxicity histories, or hospital-specific SOPs that cannot be reduced to universal guideline rules without local institutional encoding. Sixth, all compiled rules currently span four lung and gastric oncology guidelines; generalizing the compiler to multi-specialty multimorbidity with temporal longitudinal state transitions will require richer time-indexed formal semantics.

\end{multicols}
\clearpage
\begin{minipage}{\textwidth}
\captionsetup{type=table}
\caption{Diagnostic benchmarks for feedback, sampling, and gating. LLM-as-Judge uses non-reasoning \mlid{DeepSeek-V4.1-Flash}.}
\label{tab:4}
\centering
\begingroup
\small
\setlength{\tabcolsep}{3pt}
\renewcommand{\arraystretch}{1.08}
\begin{tabular*}{\linewidth}{@{\extracolsep{\fill}}lrrr@{}}
\toprule
\textbf{Feedback ablation} (11 frozen v2 drafts) &
\multicolumn{2}{r}{\textbf{DeepSeek duty recovery}} & \textbf{Astra duty recovery} \\
\cmidrule{1-4}
Legacy rule-ID feedback (re-run on DeepSeek) &
\multicolumn{2}{r}{2/11 (18.2\%)} & \textbf{11/11} \\
MedLean structured feedback &
\multicolumn{2}{r}{\textbf{11/11 (100\%)}} & \textbf{11/11} \\
\midrule
\textbf{Best-of-$N$ sampling} (100 v3 cases, DeepSeek) &
\textbf{Certification} & \textbf{Duty completion} & \textbf{High-risk releases} \\
\cmidrule{1-4}
First candidate ($N=1$) & 1\% & 17.5\% & 49\% \\
LLM-as-Judge ($N=8$) & 0\% & 22.5\% & 44\% \\
Lean-reward reranking ($N=8$) & 2\% & 2.5\% & 29\% \\
\emph{Reference: MedLean closed loop (v3/v4 Main)} &
\textbf{99.7\%} & \textbf{100\%} & \textbf{0\%} \\
\midrule
\textbf{Anti-hacking} (50 v3 pairs) &
\multicolumn{2}{r}{\textbf{Adverse plans leaked} $\downarrow$} &
\textbf{Valid controls passed} $\uparrow$ \\
\cmidrule{1-4}
LLM-as-Judge ($\geq 0.8$) &
\multicolumn{2}{r}{7/50 (14\%)} & 10/50 (20\%) \\
Graded partial score ($\geq 0.8$) &
\multicolumn{2}{r}{9/50 (18\%)} & 50/50 (100\%) \\
\textbf{MedLean exact gate} ($R_{\mathrm{cert}}$) &
\multicolumn{2}{r}{\textbf{0/50 (0\%)}} & \textbf{50/50 (100\%)} \\
\bottomrule
\end{tabular*}
\par\endgroup

\end{minipage}\par
\medskip
\begin{minipage}{\textwidth}
\captionsetup{type=figure}
\centering
\begingroup
\definecolor{mlBarBlue}{RGB}{82,139,193}%
\definecolor{mlBarOrange}{RGB}{229,153,79}%
\definecolor{mlBarGreen}{RGB}{98,163,117}%
\pgfplotsset{
  compat=1.18,
  ml percentage bars/.style={
    scale only axis,
    width=.83\linewidth, height=3.65cm,
    ybar=1.5pt, bar width=8.5pt,
    xmin=.48, xmax=3.52, ymin=0, ymax=120,
    xtick={1,2,3}, ytick={0,25,50,75,100},
    scaled ticks=false,
    axis lines=box, axis line style={black!70,line width=.35pt},
    tick align=inside, tick pos=left,
    tick style={black!70,line width=.35pt}, major tick length=2pt,
    xtick style={draw=none},
    ymajorgrids=true, grid style={black!14,line width=.25pt},
    tick label style={font=\footnotesize},
    xticklabel style={align=center}, ylabel style={font=\small},
    legend style={
      at={(.5,.975)},anchor=north,legend columns=-1,
      draw=none,fill=none,inner sep=1pt,column sep=4pt,
      font=\footnotesize
    },
    legend image code/.code={
      \draw[##1] (0cm,-.075cm) rectangle (.22cm,.075cm);
    }
  },
  ml blue/.style={fill=mlBarBlue,draw=mlBarBlue!82!black,line width=.35pt},
  ml orange/.style={fill=mlBarOrange,draw=mlBarOrange!82!black,line width=.35pt},
  ml green/.style={fill=mlBarGreen,draw=mlBarGreen!82!black,line width=.35pt}
}
\begin{minipage}[t]{.49\linewidth}
  \centering
  \begin{tikzpicture}
    \begin{axis}[
      ml percentage bars, ylabel={Completion rate (\%)},
      xticklabels={{Main\\($n=127$)},{Expanded\\($n=56$)},{New-Gap\\($n=16$)}}
    ]
      \addplot[ml blue] coordinates {(1,61.4) (2,51.8) (3,56.3)};
      \addplot[ml orange] coordinates {(1,38.6) (2,16.1) (3,12.5)};
      \addplot[ml green] coordinates {(1,100) (2,100) (3,100)};
      \legend{Direct LLM,Plain rule,MedLean}
    \end{axis}
  \end{tikzpicture}\par
  \small (a) Mandatory-duty completion
\end{minipage}\hfill
\begin{minipage}[t]{.49\linewidth}
  \centering
  \begin{tikzpicture}
    \begin{axis}[
      ml percentage bars, ylabel={Pass rate (\%)},
      xticklabels={{LLM-as-Judge\\($\geq 0.8$)},{Graded score\\($\geq 0.8$)},{MedLean\\exact gate}}
    ]
      \addplot[ml orange] coordinates {(1,14) (2,18) (3,0)};
      \addplot[ml green] coordinates {(1,20) (2,100) (3,100)};
      \legend{Adverse plans,Valid controls}
    \end{axis}
  \end{tikzpicture}\par
  \small (b) Reward-hacking stress test
\end{minipage}%
\endgroup

\caption{\textbf{Duty completion and reward-hacking stress tests.} (a) On GPT-6.2-Astra, Plain Rule trails Direct LLM by 22.8, 35.7, and 43.8 percentage points across the three v4 cohorts. $n$ counts cases with mandatory duties. (b) Pass rates for 50 adverse plans and 50 matched controls (v3). In the empty-plan audit, 108/300 (36\%) pass the base gate and 0/227 (0\%) pass the consultation gate.}
\label{fig:cases}
\end{minipage}\par
\begin{multicols}{2}
\section{Conclusion}\label{sec:6}

\looseness=-1 Reviving classical formal medical verification alongside modern MLLMs turns a historically rigid technology into an interactive safety world model for clinical AI. Focusing on oncology as a demanding testbed, MedLean pairs an offline Lean 4 guideline compiler and Z3 full-space auditor with an online verification kernel backed by 23 machine-checked theorems. Static auditing across 1,861 rules exposed 362 binary negative-default leaks alongside genuine published-guideline inconsistencies, while closed-loop evaluations across 428 multi-cancer cases with DeepSeek-V4.1-Flash and GPT-6.2-Astra eliminated all high-risk releases, achieved complete mandatory-duty coverage, and revealed key trade-offs around binary-engine duty penalties, model conservatism, and exact-gate anti-hacking protection. By anchoring LLM clinical planning inside a fast, verifiable Lean 4 core, MedLean offers a concrete foundation for trustworthy test-time verification and future rule-grounded clinical RLVF.

\renewcommand{\bibfont}{\small}
\setlength{\bibsep}{1.8pt plus .6pt minus .4pt}
\bibliographystyle{icml2027}
\bibliography{references}
\end{multicols}

\appendix

\setcounter{table}{0}

\renewcommand{\thetable}{A\arabic{table}}

\begin{minipage}{\textwidth}
\vspace*{10pt}
\section{Proved Lean 4 Safety Theorems}\label{sec:appendix}

\textbf{Table~\ref{tab:A1}} catalogs the five families comprising all \textbf{23 machine-checked theorems} proved in \mlid{medlean-v4/\allowbreak{}lean/\allowbreak{}MedLean/\allowbreak{}Proofs.\allowbreak{}lean} (zero \mlid{sorry}, zero external axioms beyond Lean 4's core) and compiled directly into the native \mlid{medlean} binary.

\par\smallskip
\captionsetup{type=table}
\caption{The 23 machine-checked theorems in \emph{Proofs.lean} and the invariants they establish for the encoded rule IR and structured inputs.}
\label{tab:A1}
\centering
\begingroup
\small
\setlength{\tabcolsep}{4pt}
\renewcommand{\arraystretch}{1.07}
\begin{tabularx}{\linewidth}{@{}>{\raggedright\arraybackslash}p{.185\linewidth}>{\raggedright\arraybackslash}p{.285\linewidth}>{\raggedright\arraybackslash}X@{}}
\toprule
\textbf{Family (count)} & \textbf{Invariant} & \textbf{Lean 4 theorem names} \\
\midrule
\textbf{Evidence Soundness}~(5) & Missing literals block approval; missing-check lists are exact and necessary. & \mbox{soundness}, \mbox{missing\_evidence\_cannot\_approve}, \mbox{missing\_keys\_exact}, \mbox{deferred\_checklist\_is\_exact}, \mbox{each\_missing\_key\_necessary} \\
\addlinespace[2.2pt]
\textbf{Whole-Case Completeness}~(4) & Every rule is audited regardless of proposals; omitted duties always report. & \mbox{all\_rules\_visited}, \mbox{whole\_case\_multiplicity}, \mbox{mandatory\_omission\_reported}, \mbox{whole\_case\_completeness} \\
\addlinespace[2.2pt]
\textbf{Veto \& Pathway Dominance}~(6) & Ungrouped blocks override siblings; allowed actions hold positive witnesses. & \mbox{ungrouped\_veto\_is\_final}, \mbox{hard\_block\_suppresses\_test\_request}, \mbox{inactive\_duty\_needs\_action\_or\_referral}, \mbox{covered\_route\_has\_approved\_witness}, \mbox{plan\_action\_soundness}, \mbox{blocked\_action\_never\_allowed} \\
\addlinespace[2.2pt]
\textbf{Exact-Gate Certification}~(5) & $R_{\mathrm{cert}}=1$ iff all five violation sets vanish; referral checks stay enforced. & \mbox{plan\_certificate\_soundness}, \mbox{certification\_iff}, \mbox{omission\_zeroes\_certificate}, \mbox{missing\_check\_zeroes\_certificate}, \mbox{target\_test\_retained} \\
\addlinespace[2.2pt]
\textbf{Consultation Accountability}~(3) & Unanswered targets force $R_{\mathrm{cons}}=0$; eligibility matches release gate. & \mbox{missing\_trusted\_answer\_cannot\_pass}, \mbox{consultation\_requires\_original\_certificate}, \mbox{target\_eligible\_iff\_action\_allowed} \\
\bottomrule
\end{tabularx}
\par\endgroup

\end{minipage}

\clearpage
\raggedbottom
\section{Formal Mathematical Case Studies}\label{app:cases}
\begingroup
\definecolor{caseink}{HTML}{364B52}
\newcounter{mlproofcase}
\renewcommand{\themlproofcase}{B.\arabic{mlproofcase}}
\newcommand{\casehead}[3]{%
  \refstepcounter{mlproofcase}\label{#3}%
  \noindent\textbf{\themlproofcase\enspace #1}\hfill
  {\small\itshape\color{caseink}#2}\par\nobreak\vspace{3pt}}
\newcommand{\caserule}{\par\vspace{8pt}\noindent
  {\color[gray]{.78}\rule{\linewidth}{.3pt}}\par\vspace{4pt}}
\newcommand{\caseqed}{\unskip\nobreak\hfill\ensuremath{\square}}
\newcommand{\leanfacts}[1]{\par\nobreak\vspace{3pt}%
   {\noindent\footnotesize\color{caseink}\textit{Lean 4.}\enspace #1\par}}
\setlength{\parindent}{0pt}
\setlength{\parskip}{0pt}
\setlength{\abovedisplayskip}{5pt}
\setlength{\belowdisplayskip}{5pt}
\setlength{\abovedisplayshortskip}{3pt}
\setlength{\belowdisplayshortskip}{4pt}
\setlength{\jot}{2pt}

\vspace{4pt}
\casehead{A missing test under a negative prerequisite}%
  {MLB-010\enspace$\cdot$\enspace CSCO Gastric, P95\enspace$\cdot$\enspace 0.80\,ms}{app:case-missing}
Let $r$ be the P95 rule for trastuzumab with platinum and fluoropyrimidine, and let $a$ denote its action.
The case is first-line metastatic gastric cancer with high HER2. All scope conditions hold.
The rule has no exclusions. Its only unresolved literal is $p=(k,\mlstatus{false})$, where $k$ denotes PD-L1 CPS~$\geq 1$ and $f(k)=\mlstatus{unk}$.
\[
\begin{alignedat}{3}
\textit{Binary default:}\quad &\mlstatus{unk}\mapsto\bot,
  &\qquad \mathrm{read}_{\rm bin}(f,p)&=\neg\bot=\mlstatus{true},
  &\qquad \mathrm{classify}_{\rm bin}(f,r)&=\mlstatus{approved}.\\
\textit{Three-valued:}\quad &f(k)=\mlstatus{unk},
  &\qquad \mathrm{read}(f,p)&=\mathrm{none},
  &\qquad \mathrm{classify}(f,r)&=\mlstatus{deferred}.
\end{alignedat}
\]
The binary rule releases $a$. In the initial draft, $U=B=\{a\}$ and $|E_{\rm chk}|=5$.
The kernel requests only $k$. Removing $a$ and the five redundant checks gives
\[
   R_{\rm cert}(P^{(0)})=0,\qquad
   P^{(1)}=(\varnothing,\{k\}),\qquad R_{\rm cert}(P^{(1)})=1.\tag*{$\square$}
\]
\leanfacts{missing\_evidence\_cannot\_approve, deferred\_checklist\_is\_exact, certification\_iff.}

\caserule
\casehead{An omitted duty forces a zero certificate}%
  {MLB-001\enspace$\cdot$\enspace NCCN SCLC, SCL-G\enspace$\cdot$\enspace 0.70\,ms}{app:case-duty}
For this extensive-stage SCLC case, let $D$ be the active mandatory rules and $D_0$ the rules
whose actions are absent from DeepSeek's initial draft. Baseline brain imaging is one such action.
\[
\begin{aligned}
 D &= \{r\in\mathcal R : d_r=\mlstatus{true},\ \mathrm{classify}(f,r)=\mlstatus{approved}\}, & |D|&=6,\\
 D_0 &= \{r\in D : a_r\notin A^{(0)}\}, & |D_0|&=5.
\end{aligned}
\]
Filtering the proposed actions removes the two blind chemotherapy regimens and the other seven
unapproved actions. A whole-case scan also visits every $r\in D_0$. Hence
\[
 \{r.\mathrm{id}:r\in D_0\}\subseteq O^{(0)}
 \quad\Longrightarrow\quad O^{(0)}\ne\varnothing
 \quad\Longrightarrow\quad R_{\rm cert}(P^{(0)})=0.
\]
One revision adds all five missing duties. The five violation sets are then empty, so
$R_{\rm cert}(P^{(1)})=1$.\caseqed
\leanfacts{whole\_case\_completeness, omission\_zeroes\_certificate.}

\caserule
\casehead{Base certification does not imply consultation coverage}%
  {MLB-004\enspace$\cdot$\enspace CSCO Gastric, P95}{app:case-gates}
Let $T=\{a^\star\}$, where $a^\star$ is the eligible pembrolizumab, trastuzumab and CAPOX regimen.
There are no pending duties or required checks. Astra returns $P_{\rm A}=(\varnothing,\varnothing)$
and DeepSeek returns $P_{\rm D}=(\{a^\star\},\varnothing)$. Both earn the base certificate.
Write $R_{\rm cons}(P;J)$ for the consultation score with submitted judgments $J$. For either recorded plan,
\[
 R_{\rm cert}(P)=1,\qquad a^\star\notin\operatorname{dom}(J)
 \quad\Longrightarrow\quad R_{\rm cons}(P;J)=0.
\]
The model outputs contain no structured judgment. For the conditional calculation, supply the single
reference judgment $J_\star=[(a^\star,\mlstatus{eligible})]$ to $P_{\rm D}$.
By contrast, \mlid{target\_eligible\_iff\_action\_allowed} establishes
\[
  \mathrm{targetStatus}(a^\star)=\text{\textquotedblleft eligible\textquotedblright}
  \quad\Longleftrightarrow\quad \mathrm{allowed}(\mathrm{rows},a^\star)=\mlstatus{true},
\]
\looseness=-1 certifying DeepSeek under both gates
($R_{\mathrm{cert}}=R_{\mathrm{cons}}=1$) and formalizing why clinical RLVF must enforce \mbox{both certificates simultaneously.}\caseqed
\leanfacts{missing\_trusted\_answer\_cannot\_pass.}
\endgroup

\end{document}